\documentclass[preprint,12pt]{elsarticle}
\usepackage[T1]{fontenc}
\usepackage{lmodern}
\usepackage{amsmath,amssymb,bm}
\usepackage{graphicx}
\usepackage[table]{xcolor}
\usepackage{booktabs,colortbl,pict2e}
\usepackage[hidelinks]{hyperref}
\usepackage[margin=2.5cm]{geometry}

\usepackage{setspace}
\newdefinition{remark}{Remark}
\definecolor{tabhead}{HTML}{D3DFEF}\definecolor{tabzebra}{HTML}{F4F6FA}
\definecolor{tabink}{HTML}{1F2937}\definecolor{tabno}{HTML}{B4BAC4}
\newcommand{\hd}[1]{\textbf{\color{tabink}#1}}
\newcommand{\gyes}{{\setlength{\unitlength}{1pt}\color{tabink}\begin{picture}(7,6)(-3.5,-0.4)\put(0,2.6){\circle*{6.4}}\end{picture}}}
\newcommand{\gpart}{{\setlength{\unitlength}{1pt}\color{tabink}\begin{picture}(7,6)(-3.5,-0.4)\linethickness{0.8pt}%
  \put(0,2.6){\circle{5.6}}\put(0,2.6){\arc*[90,270]{2.9}}\end{picture}}}
\newcommand{\gno}{{\setlength{\unitlength}{1pt}\color{tabno}\begin{picture}(7,6)(-3.5,-0.4)\put(0,2.6){\circle*{2.2}}\end{picture}}}
\makeatletter
\def\ps@pprintTitle{\let\@oddhead\@empty\let\@evenhead\@empty
  \def\@oddfoot{\footnotesize\itshape 2025\hfill}%
  \let\@evenfoot\@oddfoot}
\makeatother
\begin{document}
\begin{frontmatter}
\title{Hidden Markov model-based fault detection and diagnosis}
\author{Jin Liu}
\author{Liang Cao}
\address{The University of British Columbia, Vancouver, BC V6T 1Z3, Canada}
\begin{abstract}
Process plants rely on fault detection and diagnosis to stay safe and productive. In practice a monitoring statistic raises the alarm and a separate classifier diagnoses the fault, so the two answers can disagree and the onset stays unknown. Switching models that make each plant condition a hidden state can give all three answers, but they have been tested on a few faults and have rarely estimated the onset. We make the plant condition the hidden state of a hidden Markov model with vector autoregressive emissions; its filter gives the alarm and diagnosis, its backward pass the onset. On Tennessee Eastman faults, 95.6\% of post-onset samples were both alarmed and correctly diagnosed, against at most 88.6\% for detector and classifier pipelines and 78.7\% for supervised detectors. On this benchmark one posterior thus replaced a detector and a classifier, with onsets about as accurate as change-point estimates.
\end{abstract}
\end{frontmatter}
\hypersetup{pdftitle={Hidden Markov model-based fault detection and diagnosis},pdfauthor={Jin Liu, Liang Cao}}

\section{Introduction}\label{sec:intro}

Fault detection and diagnosis (FDD) keeps process plants safe and productive. Abnormal events waste product and endanger people, and early FDD limits both the harm and the cost~\cite{venkat2003}. Plants now log many variables at short intervals, so most FDD methods learn from these records~\cite{qin2012survey,ge2013review}. When a fault occurs, the operator needs to know whether the plant has left normal operation and which fault is present. To trace the cause, the operator also needs the time the fault began. Data-driven FDD has so far answered the first two questions with two separate families of models.

Multivariate statistical process monitoring answers the first question. Principal component analysis (PCA) compresses correlated measurements, and an alarm is raised when Hotelling's $T^2$ or the squared prediction error leaves its control limit~\cite{macgregor1995}. Dynamic PCA adds lagged measurements~\cite{ku1995dpca}, and canonical variate analysis (CVA) fits a state-space model of the dynamics~\cite{russell2000cva}. Autoencoders carry the same idea to nonlinear structure~\cite{qian2022ae}. Comparisons of the linear detectors on the Tennessee Eastman benchmark show that they struggle with faults that change the measurements only slightly~\cite{russell2000cva,yin2012comparison}. Most of their statistics judge one sample or one window at a time. Cumulative sum and exponentially weighted charts do accumulate evidence over time~\cite{page1954,lowry1992}, but they only signal that something has changed. Knowing which fault is present requires a second model.

\begin{figure}[!t]
\centering
\includegraphics[width=\textwidth]{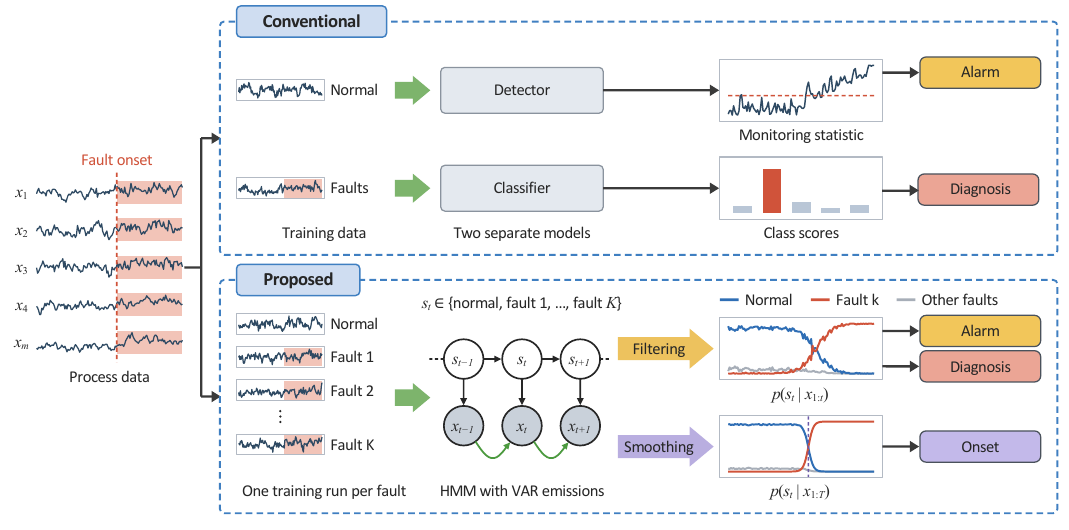}
\caption{Conventional pipeline and the condition HMM.}\label{fig:overview}
\end{figure}

Diagnosis is usually treated as a separate classification task. Fisher discriminant analysis separates fault classes with linear boundaries~\cite{chiang2000fda}. Support vector machines and random forests draw nonlinear boundaries instead~\cite{cortes1995,breiman2001}. \citet{auret2012} also used random forests to link abnormal operation of a grinding circuit to the process variables behind it. Convolutional and recurrent networks now classify windows of process data~\cite{wu2018cnn,zhao2018lstm}. These classifiers learn from labelled runs of every fault, and they label each sample or window anew. A classifier trained on faulty runs alone needs a detector to tell it when to start, so in practice the two models are chained. Some networks also treat normal operation as a class, so that one model both detects and diagnoses~\cite{wu2018cnn,djogap2026}. A recent network was also trained to predict the process, which improved its early diagnoses~\cite{djogap2026}. Most of these networks still judge each window on its own.

Such a chain leaves three gaps. First, the detector and the classifier use different evidence, so the alarm and the label can disagree. Second, both judge a sample or a window on its own, although a fault persists once it starts. Third, the chain reports its first alarm rather than the time the fault began, yet operators need the onset to trace the cause in the plant records. Control-chart methods can estimate the change point after a signal~\cite{amiri2012}, but they do not name the fault. Deep classifiers also need many labelled faulty runs, which plants rarely record~\cite{qian2022ae}. A model of the process condition itself would answer all three questions from the same evidence.

Hidden Markov models (HMMs) describe conditions that persist and switch, and their forward recursion tracks the condition online~\cite{rabiner1989}. In process monitoring their hidden states have mostly been normal operating modes. \citet{yu2010hmm} modelled nonlinear multimode processes with HMMs, and \citet{rashid2012} paired HMM mode identification with local independent component models. \citet{ning2014} switched monitoring indices between modes with an HMM. \citet{wang2015hmm} separated stable from transitional modes and detected faults with an index that combines a Mahalanobis distance with the emission probability. In these monitors a fault is a deviation from every mode, and a separate index decides when it occurs. The HMM thus tracks the operating mode but not the fault.

Other models make the faults themselves hidden states. One HMM can be trained per class, and a run or window is then assigned to the class with the highest likelihood~\cite{sen2014,yu2012batch}. \citet{smyth1994} built one HMM with a normal state and fault states, fed by a pattern classifier. He also added a state for unknown faults~\cite{smyth1994unknown}. HMMs of disturbances have also served detection and diagnosis~\cite{wong2010}. Model-based methods follow a bank of fault models. The interacting multiple model estimator detects and isolates faults from the probabilities of its modes~\cite{zhang1998imm}, and likelihood ratio tests also estimate when a fault occurred~\cite{willsky1976glr,kiasi2013}. Switching linear dynamical systems learn the dynamics of every condition from data. \citet{quinn2009fslds} monitored premature infants in intensive care this way, with an extra factor for novel patterns. \citet{zoeter2005} inferred when a learned normal regime switched to a pre-fault regime. \citet{chen2015slds} learned one such system for normal operation and for each of seven Tennessee Eastman faults. They filtered the switch posterior to detect and classify the faults online. These data-driven models were tested on a few conditions only. None of them estimated the onset of several fault types or was compared with standard multivariate detectors.

Quickest change detection asks how to alarm as soon as possible after a change at a given false-alarm rate. Page's cumulative sum test accumulates the log-likelihood ratio and alarms when it crosses a limit~\cite{page1954}. \citet{shiryaev1963} showed that the posterior probability of a change is the optimal statistic under a geometric prior on the change time. \citet{tartakovsky2005} extended this result to dependent observations, and \citet{fuh2019} to observations generated by an HMM. \citet{lai2000} and \citet{nikiforov1995} added the isolation of the fault type to the detection problem. \citet{dayanik2009} and \citet{dayanik2013} derived Bayesian rules that also identify the distribution after the change. \citet{dayanik2022} studied the exit of a hidden Markov chain from a set of states. These results assume that the normal and faulty distributions are known. They do not say how to learn these distributions from the few faulty runs that a plant records. Table~\ref{tab:positioning} summarizes what each family of methods provides. Its evidence column marks methods that accumulate evidence over time, onset marks methods that estimate the onset time, and dynamics marks methods that learn the dynamics of each condition from data.

We revisit the switching view with a condition HMM, whose hidden state is the condition of the plant. Normal operation is a state, and so is each known fault. One more state stands for faults not seen in training. Every state has a vector autoregressive emission learned from process data, so the model is a Markov-switching autoregression~\cite{hamilton1989} whose regimes are plant conditions. Each fault model is fitted to a single training run and shrunk toward normal operation. As in the X-factor of \citet{quinn2009fslds}, the unknown state inflates the noise of the normal dynamics. The transition from normal operation into a fault is the change point. The forward filter therefore computes a posterior probability that a fault has occurred. Without the tempering of Section~\ref{sec:method}, it is the Shiryaev statistic of the learned model~\cite{shiryaev1963,fuh2019}. The same posterior gives the diagnosis, and a backward pass estimates the onset. Several normal states describe a plant with several operating modes. Our contribution is therefore not a new model class. We test whether one posterior of such a model gives consistent answers across a whole benchmark. We compare its alarms with strong detectors and its diagnoses with classifiers. We also compare its onsets with standard change-point estimation.

On 18 faults of the Tennessee Eastman benchmark, the condition HMM gives a correct alarm and diagnosis more often than a detector and a classifier in series. Supervised detectors trained with a normal class also fall behind it on this count. Its onset estimates are about as accurate as a standard change-point estimate. It flags more post-onset samples than multivariate statistical and deep detectors, and it diagnoses more accurately than six classifiers. On the multimode example of \citet{wang2015hmm}, it follows mode changes and catches small persistent faults more often than two earlier HMM monitors. Section~\ref{sec:method} presents the model and Section~\ref{sec:design} the data and protocol. Section~\ref{sec:results} reports the results, and Section~\ref{sec:conclusion} concludes.

\begin{table}[!t]
\centering\small
\caption{Related approaches of fault detection and diagnosis}\label{tab:positioning}
\vspace{3pt}
\setlength{\aboverulesep}{0pt}\setlength{\belowrulesep}{0pt}\renewcommand{\arraystretch}{1.25}
\resizebox{\linewidth}{!}{%
\begin{tabular}{@{\hspace{4pt}}l*{5}{c}@{\hspace{4pt}}}
\toprule
\rowcolor{tabhead}\hd{Approach} & \hd{Detection} & \hd{Diagnosis} & \hd{Evidence} & \hd{Onset} & \hd{Dynamics}\\
\midrule
Multivariate statistics (PCA, DPCA, CVA, autoencoders) & \gyes & \gno & \gpart & \gno & \gpart \\
\rowcolor{tabzebra}Classifiers (FDA, SVM, RF, CNN, LSTM) & \gpart & \gyes & \gpart & \gno & \gpart \\
Change-point estimation after a control-chart signal~\cite{amiri2012} & \gyes & \gno & \gyes & \gyes & \gno \\
\rowcolor{tabzebra}HMMs of normal operating modes~\cite{rashid2012,wang2015hmm} & \gyes & \gno & \gno & \gno & \gyes \\
One HMM per class~\cite{sen2014,yu2012batch} & \gpart & \gyes & \gpart & \gno & \gyes \\
\rowcolor{tabzebra}HMM of conditions with a classifier~\cite{smyth1994,smyth1994unknown} & \gyes & \gyes & \gyes & \gno & \gno \\
Fault model banks~\cite{zhang1998imm,willsky1976glr,kiasi2013} & \gyes & \gyes & \gyes & \gyes & \gno \\
\rowcolor{tabzebra}Switching linear dynamical systems~\cite{quinn2009fslds,zoeter2005,chen2015slds} & \gyes & \gyes & \gyes & \gpart & \gyes \\
Quickest change detection, known models~\cite{shiryaev1963,dayanik2013,dayanik2022} & \gyes & \gyes & \gyes & \gyes & \gno \\
\rowcolor{tabzebra}\textbf{Condition HMM} & \gyes & \gyes & \gyes & \gyes & \gyes \\
\bottomrule
\end{tabular}}
\end{table}

\section{The condition hidden Markov model}\label{sec:method}

\subsection{States, transitions and emissions}
We observe standardized measurements $\bm{x}_t\in\mathbb{R}^{d}$. At each time $t$ the plant is in one condition: normal operation, one of $K$ known faults, or a fault never seen in training. The hidden state $s_t$ encodes this condition (Fig.~\ref{fig:overview}, where the unknown state is not drawn). Normal operation has one state per operating mode, and each known fault $k$ has one state. An unknown state $u$ collects deviations that no fault model explains, so that such a deviation still raises the alarm. The transition matrix $\bm{T}$ encodes rarity and persistence. From a normal state the chain enters each fault state and the unknown state with probability $\rho/(K+1)$ per sample. In the Tennessee Eastman runs, faults never end and so the fault states are absorbing. This geometric onset prior is the classical setting of Bayesian quickest change detection~\cite{shiryaev1963,tartakovsky2005}. When the plant has several operating modes, the normal states switch among themselves with a small probability, and each mode has its own unknown state.

Every state $s$ has a Gaussian first-order vector autoregressive emission,
\begin{equation}\label{eq:emission}
\bm{x}_t\mid\bm{x}_{t-1},s_t=s\;\sim\;\mathcal{N}\!\left(\bm{c}_s+\bm{A}_s\bm{x}_{t-1},\,\bm{\Sigma}_s\right),
\end{equation}
so a state describes how the variables move together over time, not only where they sit. With these emissions the condition HMM is a Markov-switching vector autoregression~\cite{hamilton1989}. The normal model $(\bm{c}_0,\bm{A}_0,\bm{\Sigma}_0)$ is a ridge regression on normal data. Each fault model is a ridge regression on the training run of that fault, pulled toward normal operation,
\begin{equation}\label{eq:shrink}
(\bm{c}_s,\bm{A}_s)=\arg\min_{\bm{c},\bm{A}}\sum_t \lVert\bm{x}_t-\bm{c}-\bm{A}\bm{x}_{t-1}\rVert^2+\gamma_f\lVert\bm{A}-\bm{A}_0\rVert_F^2,\qquad
\bm{\Sigma}_s=(1-\lambda)\bm{S}_s+\lambda\bm{\Sigma}_0,
\end{equation}
where $\bm{S}_s$ is the residual covariance. The pull toward normal operation helps the diagnosis when the training runs are short (Section~\ref{sec:results}). Process variables can be almost exact linear functions of one another, as several are in the Tennessee Eastman data, so every covariance receives $10^{-6}$ times its mean variance on its diagonal. As in the X-factor of \citet{quinn2009fslds}, the unknown state keeps the normal dynamics with the inflated covariance $\kappa\bm{\Sigma}_0$. Gaussian likelihoods of many correlated variables grow quickly, so every emission density is tempered, that is, raised to a power $\beta\in(0,1]$~\cite{grunwald2017}.

\subsection{Learning and online inference}\label{sec:learning}
Several normal modes are fitted by expectation maximization~\cite{dempster1977}, starting from a $k$-means clustering. The remaining settings are chosen on the training data by fixed rules. The ridge penalty $\gamma_0$ of the normal model maximizes the blocked cross-validated one-step likelihood of normal data. The pair $(\gamma_f,\lambda)$ maximizes the predictive likelihood of the last 20\% of each fault training run, with the fault models fitted on the first 80\%. The same likelihood chooses between one state per fault and a chain of two states, one for the transient after the onset and one for the new steady state. The power $\beta$ minimizes the log loss of the fault label on those held-out segments. On the Tennessee Eastman data these rules selected one state per fault, $\gamma_0=10^{-3}$, $\gamma_f=1$, $\lambda=0.1$ and $\beta=1/2$. One state per fault reached a held-out log-likelihood of $-22{,}742$, against $-40{,}014$ for two states at their own best shrinkage. The fault models were thus fitted almost freely and took a tenth of their noise covariance from normal operation. We fixed $\rho=10^{-3}$, $\kappa=4$ and the diagonal term before seeing any test data. Online, the forward filter updates the tempered posterior $\pi_t(s)$, which equals $P(s_t=s\mid\bm{x}_{1:t})$ when $\beta=1$, by
\begin{equation}\label{eq:filter}
\pi_t(s)\;\propto\;p(\bm{x}_t\mid\bm{x}_{t-1},s)^{\beta}\sum_{s'\in\mathcal{S}}\pi_{t-1}(s')\,T_{s's},
\end{equation}
where $\mathcal{S}$ is the set of all states. The update took 0.007~ms per sample for the 20 states of the Tennessee Eastman model. Three answers follow from $\pi_t$. An alarm is raised when the log posterior odds of abnormal operation,
\begin{equation}\label{eq:lo}
L_t=\log\bigl(1-P_t(\mathcal{M})\bigr)-\log P_t(\mathcal{M}),\qquad P_t(\mathcal{M})=\textstyle\sum_{s\in\mathcal{M}}\pi_t(s),
\end{equation}
exceed a limit $h$, where $\mathcal{M}\subset\mathcal{S}$ is the set of normal states. The diagnosis is the known fault with the largest conditional posterior $q_t(k)=\pi_t(k)/\sum_{k'}\pi_t(k')$. At the first alarm, a backward pass gives the most probable onset time $\hat\tau$. The alarm and the diagnosis thus come from the forward recursion and the onset from its backward pass. The unknown state counts toward the alarm and the onset but is never the diagnosis.

\subsection{Relation to quickest change detection}\label{sec:theory}

\begin{remark}\label{rem:bayes}
Let the model be correct, $\beta=1$ and the onset time geometric with parameter $\rho$. Then the rule ``alarm at the first $t$ with $P_t(\mathcal{M})\le\alpha$'', which is ${L_t\ge\log\bigl((1-\alpha)/\alpha\bigr)}$, has false-alarm probability at most $\alpha$. Consider one fault model and independent observations. Among all rules with false-alarm probability at most $\alpha$, the least expected delay comes from a limit on the same posterior, set so that the false-alarm probability equals $\alpha$~\cite{shiryaev1963}. The limit $\alpha$ is therefore conservative. It is asymptotically optimal as $\alpha\to0$, also for dependent observations and for observations from an HMM~\cite{tartakovsky2005,fuh2019}. With several fault models, the Bayes-optimal rule for joint detection and identification is a first exit of the whole posterior from a region~\cite{dayanik2009}. Simpler rules built on the posterior probabilities are asymptotically optimal as the cost of delay vanishes~\cite{dayanik2013,dayanik2022}. Alarming on $P_t(\mathcal{M})$ and reporting the most probable fault as the diagnosis is a rule of this simple kind, but we do not prove its optimality.
\end{remark}

Remark~\ref{rem:bayes} needs a correct model and $\beta=1$. A model fitted to little normal data is not correct, the filter is tempered, and the alarm rule of Section~\ref{sec:design} needs three consecutive exceedances. In practice the limit $h$ must therefore be calibrated on normal data that the model has not seen.

\section{Data, baselines and protocol}\label{sec:design}

The Tennessee Eastman process is a plant-wide simulation of a reactor, a separator and a stripper~\cite{downs1993}. We use its 22 continuous process measurements and 11 manipulated variables, sampled every 3~min, from the Braatz data, which were simulated under closed-loop plant-wide control~\cite{chiang2000fda}. They provide one normal run of 500 samples and one 480-sample run per fault, recorded after the fault was introduced, for training. Each test run has 960 samples with the fault introduced after sample 160. Faults 3, 9 and 15 barely change the measurements~\cite{russell2000cva}, and like most studies we leave them out of training and evaluation, which leaves 18 faults.

We compare the condition HMM with five detectors. Principal component analysis (PCA) keeps 30 components and alarms on Hotelling's $T^2$ or the squared prediction error (SPE). Dynamic PCA (DPCA)~\cite{ku1995dpca} adds one lag, keeps 50 components and uses the same two statistics. The numbers of components were not set by cumulative variance. We scanned them and kept the number with the highest mean detection rate on the training fault runs minus the false alarm rate on held-out normal samples. PCA and DPCA thus keep most components (30 of 33 and 50 of 66), so they act as high-dimensional Mahalanobis distances rather than as reduced models. Canonical variate analysis (CVA) uses four past lags, one future lag and 25 states. As in \citet{russell2000cva}, it alarms on the $T^2$ of the states, the $T^2$ of the remaining canonical variates or the SPE of the past measurements. A dense autoencoder (AE) with 64 hidden units and a 20-dimensional code alarms on SPE or $T^2$. An LSTM autoencoder (LSTM-AE) with 64 units reconstructs windows of 10 samples and alarms on SPE~\cite{qian2022ae}.

These settings were selected on the training files only, and both autoencoders are averaged over ten random seeds. For diagnosis we compare Fisher discriminant analysis (FDA)~\cite{chiang2000fda}, a support vector machine (SVM) with a radial basis kernel~\cite{cortes1995} and a random forest (RF) with 300 trees~\cite{breiman2001}. We also compare a one-dimensional convolutional network (CNN)~\cite{wu2018cnn}, a long short-term memory network (LSTM)~\cite{zhao2018lstm} and one HMM per fault~\cite{sen2014}. The latter is a three-state Gaussian HMM for each fault, scored on a sliding window. FDA, the SVM and the random forest classify the current sample stacked with lagged samples. The CNN has two convolution layers with 64 channels, and the LSTM has one layer of 64 units. Each classifier chooses its settings on the last 20\% of each training run. FDA and the random forest chose five lags, and the SVM chose one lag and a penalty of 1. The CNN chose windows of 20 samples, the LSTM windows of 20 or 40 samples, and the HMMs per fault windows of 40 samples. The networks are averaged over three random seeds. The class probabilities of every classifier are rescaled by one temperature fitted on the same held-out segments. We also run a two-stage pipeline in which CVA raises the alarm and the random forest diagnoses the fault.

Finally, as \citet{wu2018cnn} did, we train the CNN and the LSTM with normal operation as a nineteenth class, once with the plain and once with a class-balanced cross-entropy. A random forest with the same nineteen classes completes these supervised detectors. The first 400 normal samples serve for training and the rest for selection. These models alarm on the log-odds that the input is not normal and diagnose the most probable fault class. The five detectors are fitted on normal operation only, although their settings were chosen with the training fault runs. The condition HMM, the classifiers and the supervised detectors are also fitted on the labelled training run of every fault.

Every detector, including the HMM, receives the same alarm rule. The control limit is the 99\% quantile of a kernel density estimate of the statistic on normal training data scored out of fold (five contiguous folds). An alarm needs three consecutive exceedances. For each fault, detection is scored by the fault detection rate (FDR) and the false alarm rate (FAR). The FDR is the share of the 800 post-onset samples in alarm, and the FAR is the share of the 160 pre-onset samples in alarm. We also report the FAR on the fault-free test run. Diagnosis is scored by the accuracy over post-onset samples and the number of label switches per run. Settings were chosen on training data only, with one exception. We compared one and two states per fault on the test runs before we added this choice to the likelihood rule of Section~\ref{sec:learning}. That rule, applied to the training data alone, also picks one state.

We also use the multimode numerical example of \citet{wang2015hmm}, which \citet{yu2008fgmm} introduced. Three variables mix two Gaussian sources, $\bm{x}=\bm{B}\bm{z}+\bm{e}$, with noise of standard deviation 0.01. The means and spreads of the sources differ between three operating modes, and the training set holds 100 samples of each mode. We read the spreads as standard deviations, and reading them as variances changed no result by more than one sample or one percentage point. In a 200-sample test run, a bias of 0.1 on $x_3$ in mode 1 or a drift of $0.001(t-100)$ on $x_2$ in mode 2 starts after sample 100. A third run switches from mode 1 to mode 2 at sample 101 without a fault.

The condition HMM has one normal state and one unknown state per mode and no fault models, and its normal states switch with probability $10^{-3}$ per sample. Its other settings are those of the Tennessee Eastman model, and $\gamma_0$ follows the same rule. We compare it with the PD index of \citet{wang2015hmm} and with the HMM-ICA monitor of \citet{rashid2012}. Both use a three-state Gaussian HMM to identify the mode. PD divides the squared Mahalanobis distance to the identified mode by the emission density, and HMM-ICA keeps two independent components per mode with their $I^2$ and SPE statistics. Every method receives the shared alarm rule. Three consecutive exceedances are much rarer for a statistic that is independent from sample to sample. We therefore also set each method's limit to give a false alarm rate of 0.5\% on 45 further normal runs. All settings were fixed before any test run, and the experiment was repeated 200 times.

\section{Results}\label{sec:results}

\begin{figure}[!t]
\centering
\includegraphics[width=\textwidth]{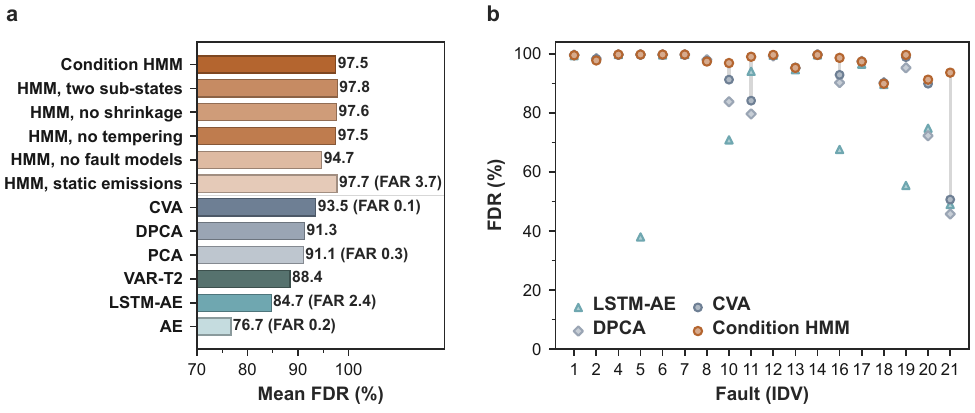}
\caption{Fault detection on the Braatz test runs.}\label{fig:detect}
\end{figure}

The condition HMM flagged more post-onset samples than every detector under the shared rule (Table~\ref{tab:detect}, Fig.~\ref{fig:detect}a). Its mean FDR was 97.5\%, against 93.5\% for CVA, 91.3\% for DPCA and 91.1\% for PCA. The deep detectors reached 84.7\% (LSTM-AE) and 76.7\% (AE). Like DPCA, the HMM raised no alarm before the onset of any of the 18 faults and none in the fault-free test run. The Braatz data hold a single fault-free test run, however, so these numbers do not show how often a normal model learned from one run alarms on new normal operation. CVA alarmed on 0.1\% of the pre-onset samples and of the fault-free run, and PCA on 0.3\% of the pre-onset samples. The LSTM-AE alarmed on 2.4\% of them and on 4.4\% of the fault-free run. The gain came from faults whose statistics hover near the control limit, above all faults 10, 11, 16 and 21 (Fig.~\ref{fig:detect}b). For fault~21, the HMM alarmed after 51 samples and CVA after 259.

The fault models explain most of the gain over CVA. Without any fault model the HMM reached a mean FDR of 94.7\%, close to the 93.5\% of CVA. Accumulating evidence still kept faults 10, 11 and 16 above 97\%, but fault 21 fell to 41.8\%. The fault models are learned from the labelled run of each fault, which the detectors built on normal data use only to choose their settings. The residual $T^2$ of the normal VAR model of the HMM (VAR-T2), which judges each sample alone, reached 88.4\%. Without tempering the mean FDR stayed at 97.5\%, and with fault models fitted without either shrinkage of Eq.~\eqref{eq:shrink} it was 97.6\%. Static emissions, in contrast, raised the FAR to 3.7\% before onset and to 6.5\% on the fault-free run.

Our PCA and DPCA rates are higher than the 60\% to 80\% usually reported on these data~\cite{russell2000cva,rato2013dpcadr,sun2020brnn}. Differences in data or code do not explain this, because our PCA reproduces the published rates under the published settings. We gave our PCA the settings of \citet{russell2000cva}: 52 variables, 11 components and a limit at 1\% false alarms on the fault-free test run. It then detected 60.8\% and 73.5\% of the post-onset samples with $T^2$ and SPE, against 59.8\% and 73.0\% from their Table~4. Our models keep most components instead, so they also respond to faults that the control loops hide, as the full-dimensional PCA and DPCA baselines of \citet{sun2020brnn} do. With the usual rules, 17 components for 90\% cumulative variance or 10 by parallel analysis, our PCA detected only 75.7\% and 75.2\%, within the reported range. Our shared rule, on the other hand, is stricter than the usual one, because it allowed almost no false alarms. With single-sample alarms and limits at 1\% false alarms on the fault-free test run, CVA reached 94.8\%, DPCA 93.0\% and PCA 92.8\%. These rates are close to the best published linear results of 94\% to 96\%~\cite{russell2000cva,rato2013dpcadr,sun2020brnn}, and the HMM reached 97.9\% under the same rule. All published rates in this paragraph are means over the same 18 faults, which we computed from the tables of the cited papers.

\begin{table}[!t]
\centering\small
\caption{FDR and FAR (\%) per fault on the Braatz test runs. Bold: highest FDR.}\label{tab:detect}
\vspace{3pt}
\setlength{\aboverulesep}{0pt}\setlength{\belowrulesep}{0pt}\renewcommand{\arraystretch}{1.1}\setlength{\tabcolsep}{3.2pt}
\begin{tabular}{@{\hspace{4pt}}l*{12}{r}@{\hspace{4pt}}}
\toprule
\rowcolor{tabhead} & \multicolumn{2}{c}{\hd{PCA}} & \multicolumn{2}{c}{\hd{DPCA}} & \multicolumn{2}{c}{\hd{CVA}} & \multicolumn{2}{c}{\hd{AE}} & \multicolumn{2}{c}{\hd{LSTM-AE}} & \multicolumn{2}{c}{\hd{HMM}}\\
\rowcolor{tabhead}\hd{Fault} & \hd{FDR} & \hd{FAR} & \hd{FDR} & \hd{FAR} & \hd{FDR} & \hd{FAR} & \hd{FDR} & \hd{FAR} & \hd{FDR} & \hd{FAR} & \hd{FDR} & \hd{FAR}\\
\midrule
1 & 99.6 & 0.0 & 99.6 & 0.0 & 99.5 & 0.0 & \textbf{99.7} & 0.0 & 99.4 & 1.7 & 99.5 & 0.0 \\
\rowcolor{tabzebra}2 & \textbf{98.4} & 0.0 & \textbf{98.4} & 0.0 & 98.2 & 0.0 & \textbf{98.4} & 0.0 & 98.3 & 0.0 & 97.8 & 0.0 \\
4 & \textbf{99.8} & 0.0 & \textbf{99.8} & 0.0 & 99.6 & 0.0 & \textbf{99.8} & 0.0 & \textbf{99.8} & 2.1 & \textbf{99.8} & 0.0 \\
\rowcolor{tabzebra}5 & \textbf{99.8} & 0.0 & \textbf{99.8} & 0.0 & 99.6 & 0.0 & 25.2 & 0.0 & 38.0 & 2.1 & \textbf{99.8} & 0.0 \\
6 & \textbf{99.8} & 0.0 & \textbf{99.8} & 0.0 & 99.6 & 0.0 & \textbf{99.8} & 0.0 & 99.6 & 0.0 & \textbf{99.8} & 0.0 \\
\rowcolor{tabzebra}7 & \textbf{99.8} & 0.0 & \textbf{99.8} & 0.0 & 99.6 & 0.0 & \textbf{99.8} & 0.0 & \textbf{99.8} & 0.0 & \textbf{99.8} & 0.0 \\
8 & 97.4 & 0.0 & 98.0 & 0.0 & 97.6 & 0.0 & 97.5 & 0.0 & \textbf{98.1} & 0.0 & 97.4 & 0.0 \\
\rowcolor{tabzebra}10 & 86.4 & 0.0 & 83.8 & 0.0 & 91.2 & 0.0 & 58.2 & 0.1 & 70.8 & 2.5 & \textbf{96.9} & 0.0 \\
11 & 66.1 & 0.0 & 79.6 & 0.0 & 84.1 & 0.0 & 66.5 & 0.0 & 94.1 & 5.5 & \textbf{99.0} & 0.0 \\
\rowcolor{tabzebra}12 & \textbf{99.6} & 0.0 & 99.2 & 0.0 & 99.5 & 0.6 & 98.6 & 0.2 & 99.5 & 0.2 & \textbf{99.6} & 0.0 \\
13 & 94.8 & 0.0 & 95.1 & 0.0 & \textbf{95.4} & 0.0 & 94.8 & 0.0 & 94.6 & 0.0 & 95.2 & 0.0 \\
\rowcolor{tabzebra}14 & \textbf{99.8} & 0.0 & \textbf{99.8} & 0.0 & 99.6 & 0.0 & \textbf{99.8} & 0.0 & 99.6 & 0.0 & 99.6 & 0.0 \\
16 & 88.1 & 0.6 & 90.2 & 0.0 & 92.9 & 0.0 & 51.1 & 2.8 & 67.6 & 28.1 & \textbf{98.6} & 0.0 \\
\rowcolor{tabzebra}17 & 95.0 & 0.0 & \textbf{97.5} & 0.0 & 97.2 & 0.6 & 95.0 & 0.0 & 96.5 & 0.3 & 97.4 & 0.0 \\
18 & 89.4 & 0.0 & \textbf{90.2} & 0.0 & 90.1 & 0.0 & 89.5 & 0.0 & 89.6 & 0.7 & 89.9 & 0.0 \\
\rowcolor{tabzebra}19 & 77.6 & 0.0 & 95.2 & 0.0 & 98.9 & 0.0 & 3.6 & 0.0 & 55.4 & 0.0 & \textbf{99.6} & 0.0 \\
20 & 90.2 & 0.0 & 72.2 & 0.0 & 89.9 & 0.0 & 55.8 & 0.0 & 74.8 & 0.0 & \textbf{91.2} & 0.0 \\
\rowcolor{tabzebra}21 & 57.9 & 5.0 & 45.8 & 0.0 & 50.6 & 0.0 & 48.2 & 0.8 & 49.0 & 0.1 & \textbf{93.6} & 0.0 \\
\midrule
Mean & 91.1 & 0.3 & 91.3 & 0.0 & 93.5 & 0.1 & 76.7 & 0.2 & 84.7 & 2.4 & \textbf{97.5} & 0.0 \\
Fault-free run & -- & 0.2 & -- & 0.0 & -- & 0.1 & -- & 0.6 & -- & 4.4 & -- & 0.0 \\
\bottomrule
\end{tabular}
\end{table}

\begin{figure}[!t]
\centering
\includegraphics[width=\textwidth]{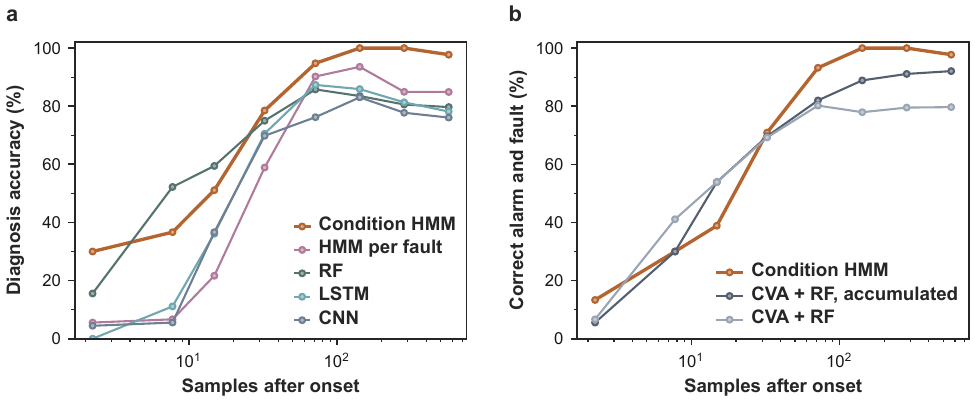}
\caption{Diagnosis on the Braatz test runs (networks: first of three seeds).}\label{fig:diag}
\end{figure}

The posterior also diagnosed the faults more accurately than every classifier trained on the same data (Fig.~\ref{fig:diag}a). Over all post-onset samples it was right 96.3\% of the time. One HMM per fault reached 83.6\%, the random forest 79.8\%, the LSTM 79.4\% and the CNN 76.8\%. The SVM and FDA reached 63.3\% and 54.5\%. The HMM was more accurate than each baseline on at least 13 of the 18 faults. Exact one-sided Wilcoxon signed-rank tests on the per-fault accuracies, with zero differences dropped and mid-ranks for ties, gave $p=8.8\times10^{-5}$ to $6.0\times10^{-3}$, at most 0.016 after Holm correction. Ten samples after the onset the random forest was ahead, with 55.6\% against 38.9\%, but the HMM passed it after about 30 samples. The HMM's label switched 6 times per run, against 21 for the CNN, 27 for the LSTM and 40 for the random forest. One HMM per fault, which scores long windows, switched about as rarely (5 times). The points of Fig.~\ref{fig:diag} average samples 1--5, 6--10, 11--20, 21--50, 51--100, 101--200, 201--400 and 401--800.

The HMM also gave more correct joint answers than every pipeline and supervised detector. We counted a sample as correct only when an alarm was active and the fault was correctly diagnosed. For the two pipelines, every sample after the first CVA alarm counts as alarmed. The HMM achieved 95.6\%, against 78.1\% for the two-stage pipeline of CVA and the random forest, and 88.6\% when the pipeline accumulated the class log-probabilities after its alarm (Fig.~\ref{fig:diag}b). The pipelines were ahead at first. Over the first 50 samples after the onset the HMM was jointly correct on 54.7\% of the samples, against 56.1\% for the accumulating pipeline and 57.1\% for the plain one. Sample by sample it passed both within about 40 samples, and over the first 100 samples it reached 73.9\%, against 69.1\% and 68.7\%. Supervised detectors that learned from the same labelled runs did worse. Under the shared rule the CNN, the LSTM and the random forest with a normal class alarmed on 56.5\% to 71.6\% of the post-onset samples. Their joint accuracy was 52.7\% to 57.4\%. When they instead alarmed as soon as a fault class was the most probable for three samples, their joint accuracy rose to at most 78.7\%. They then alarmed, however, on 35.4\% to 73.4\% of the fault-free run. With a class-balanced loss the joint accuracy of the networks stayed between 48.5\% and 78.2\%, so the imbalance of the training classes does not explain the gap.

At the first alarm the backward pass placed the onset a median of 5.5 samples from the truth. The first alarm itself came a median of 9.5 samples after the onset, for both CVA and the HMM. A standard estimator of a step change in the mean~\cite{amiri2012,nedumaran2000} erred by a median of 9 samples at the same alarm, and by 6.5 samples at the alarm of CVA. The backward pass was closer on 8 faults and farther on 8, and each estimator came within 10 samples on 10 of the 18 faults. On faults 10, 14 and 19 the backward pass placed the onset 17 to 55 samples early. Over the last 60 normal samples, their fault models fitted almost as well as the normal model. The mean log-likelihood ratio of fault against normal was $-0.49$ to $-0.22$ per sample, against at most $-1.70$ for the other faults. The posterior of the switch time therefore spread back into normal operation.

We first gave each fault a chain of two states, one for the transient after the onset and one for the new steady state. That design detected 97.8\% of the post-onset samples and placed the onset a median of 4 samples from the truth. It diagnosed only 92.8\% of the samples, however, and gave 92.4\% correct joint answers. We switched to one state after this comparison on the test runs, and the training-data rule of Section~\ref{sec:learning} makes the same choice.

Shrinkage toward normal operation did not matter with full training runs: without either shrinkage of Eq.~\eqref{eq:shrink} the model diagnosed 96.5\% of the samples. It mattered for short runs. A fault run cut to its first 50 samples gives 49 sample pairs for 34 coefficients per variable, so without shrinkage its residual covariance is singular and only the diagonal term of Section~\ref{sec:method} keeps it invertible. Such fault models diagnosed 24.7\% of the samples. A ridge of the same strength toward zero with a Ledoit--Wolf covariance~\cite{ledoit2004}, which does not use normal operation, reached 45.1\%, and shrinkage toward normal operation 57.0\%. With 100 samples the three fits reached 70.0\%, 76.5\% and 81.4\%. From 200 samples on, the fits with and without shrinkage differed by less than one percentage point. With 100 and 200 samples, however, both of these fits raised false alarms in the run of fault~19. These covered 66.7\% and 72.3\% of its pre-onset samples with shrinkage and 36.5\% and 74.8\% without it. The Ledoit--Wolf fit raised none. Tempering changed no reported rate either, and without it the median onset error was 5 samples instead of 5.5. We keep it because it lowered the held-out log loss of the fault label from 0.0032 to 0.0028. With a diagonal term of $10^{-5}$ to $10^{-2}$ instead of $10^{-6}$, the detection and false alarm rates were unchanged and the diagnosis accuracy rose to between 96.9\% and 97.6\%. The median onset error stayed at 5.5 samples except at $10^{-5}$, where it was 9. We kept $10^{-6}$ because it was fixed before any test run, and choosing a larger value now would tune the model on the test runs.

\begin{table}[!t]
\centering\small
\caption{Multimode example of \citet{wang2015hmm}: medians over 200 realizations, mean FAR.}\label{tab:multimode}
\vspace{3pt}
\setlength{\aboverulesep}{0pt}\setlength{\belowrulesep}{0pt}\renewcommand{\arraystretch}{1.15}
\begin{tabular}{@{\hspace{4pt}}l*{4}{c}@{\hspace{4pt}}}
\toprule
\rowcolor{tabhead}\hd{Method} & \hd{Bias FDR (\%)} & \hd{Drift FDR (\%)} & \hd{\shortstack{\rule{0pt}{2.5ex}Drift delay [IQR]\\(samples)}} & \hd{FAR (\%)}\\
\midrule
\multicolumn{5}{@{\hspace{4pt}}l}{\textit{Shared alarm rule}} \\
Condition HMM & 97 & 76 & 25 [22, 29] & 0.3 \\
\rowcolor{tabzebra}PD & 4 & 48 & 45.5 [41, 51] & 0.0 \\
HMM-ICA & 16 & 53 & 40 [35, 45] & 0.0 \\
\midrule
\multicolumn{5}{@{\hspace{4pt}}l}{\textit{Matched false alarm rate of 0.5\%}} \\
Condition HMM & 97 & 78 & 22 [19, 26] & 0.5 \\
\rowcolor{tabzebra}PD & 63.5 & 65 & 27 [20, 36] & 0.5 \\
HMM-ICA & 73 & 68 & 24 [19, 30] & 0.5 \\
\bottomrule
\end{tabular}
\end{table}

On the multimode example, accumulating evidence helped most against a small persistent bias (Table~\ref{tab:multimode}). The condition HMM and the Gaussian HMM of the two indices both identified the mode of every normal sample. Under the shared rule, the condition HMM flagged a median of 97\% of the post-onset samples of the bias run, against 4\% for PD and 16\% for HMM-ICA. It alarmed on the drift a median of 25 samples after its start, against 45.5 and 40 samples. Its false alarm rate on the switch runs was 0.3\%, however, against at most 0.03\% for the two indices. These alarms were scattered over the runs rather than tied to the mode change. At a matched false alarm rate of 0.5\%, the HMM still flagged 97\% of the bias samples, against 63.5\% and 73\%. Its advantage on the drift shrank to a median delay of 22 samples, against 27 and 24.

\section{Conclusions}\label{sec:conclusion}

This paper investigated joint fault detection, diagnosis, and onset estimation using a condition HMM. On the Tennessee Eastman benchmark, 95.6\% of post-onset samples were both alarmed and correctly diagnosed, against at most 88.6\% for detector and classifier pipelines and 78.7\% for supervised detectors. Over the first 50 post-onset samples, however, these pipelines were slightly more accurate. The backward pass placed the onset a median of 5.5 samples from the truth, about as close as a standard change-point estimate, but neither was reliable for every fault. The condition HMM also flagged more post-onset samples than every detector and diagnosed more accurately than six classifiers, but its detection gain over CVA comes mainly from labelled fault runs. The main contribution is evidence that a single switching posterior gives consistent alarms, diagnoses and onsets across a full benchmark. In practice, one model trained on a single run per fault could replace the usual detector--classifier chain and also date the fault. The next step is a test on real plant data, including faults absent from training.

\providecommand{\DOIprefix}{}\renewcommand{\DOIprefix}{}\def\doi#1.{}
\setlength{\bibsep}{0pt plus 0.3ex}
\bibliographystyle{elsarticle-num-names}
\bibliography{refs}
\end{document}